\documentclass[12pt,a4paper]{article}

\usepackage[utf8]{inputenc}
\usepackage[margin=1in]{geometry}
\usepackage{graphicx}
\usepackage{amsmath}
\usepackage{amssymb}
\usepackage{booktabs}
\usepackage{caption}
\usepackage{subcaption}
\usepackage[colorlinks=true,citecolor=blue,linkcolor=blue,urlcolor=blue]{hyperref}
\usepackage{xcolor}
\usepackage{algorithm}
\usepackage{algorithmic}
\usepackage{adjustbox}
\usepackage{float}
\usepackage{bbm}
\usepackage{cite}
\usepackage{multirow}
\usepackage{arydshln}
\usepackage{placeins}

\usepackage{authblk}

\title{Detecting Prescribed Fire with AlphaEarth Foundations Embeddings}

\author[1,2]{Zachary Crennen\thanks{Corresponding author: \href{mailto:zcrennen@ucsd.edu}{zcrennen@ucsd.edu}}}
\author[1,3]{Patrick N. Hadinata}
\author[1]{Adam Atchley}
\author[4]{Michael Gallagher}
\author[1,2]{Rodman Linn}

\affil[1]{Earth and Environmental Sciences Division, Los Alamos National Laboratory}
\affil[2]{Halıcıoğlu Data Science Institute, University of California, San Diego}
\affil[3]{Department of Civil and Environmental Engineering, University of California, Los Angeles}
\affil[4]{Northern Research Station, USDA Forest Service}

\date{\today}

\begin{document}

\maketitle

\begin{abstract}
Although wildfire activity is extensively mapped, prescribed fire is generally less comprehensively documented despite its importance for land management. We use AlphaEarth Foundations (AEF) embeddings, compact learned representations that integrate multiple remote-sensing signals, to distinguish prescribed fire from broader patterns of landscape change. Simple comparisons of AEF embeddings, such as measuring the magnitude of change between time points, can reveal that a landscape has changed but not necessarily what kind of change occurred. We evaluate whether models trained on labeled examples of prescribed fire can isolate fire-related signals from the broader space of landscape change captured by AEF embeddings. Random Forest, TabPFN, Temporal Convolutional Network (TCN), and Transformer models were trained on annual 10 m AEF embeddings from 2017–2024 across seven sites and compared with a cosine-similarity change-magnitude baseline. Supervised models outperformed the baseline at every site, with the strongest models achieving balanced accuracies of up to 0.94, although performance varied across sites and architectures. Feature-importance analysis further showed that the embedding dimensions driving predictions differed across sites, suggesting that the models learned partly site-specific fire signatures rather than a single transferable fire signal. These results demonstrate that labeled examples can help models recover fire-specific signals from AEF representations. With further validation across sites and processes, this framework could support other change-attribution tasks, including disturbance monitoring, recovery mapping, and land-cover conversion.
\end{abstract}

\section{Introduction}

Prescribed fire is an important land-management tool for reducing hazardous fuels, maintaining fire-adapted ecosystems, restoring habitat, and protecting communities in fire-prone landscapes \cite{Davis2024,Kelp}. Unlike many large wildfires, prescribed burns can be difficult to document consistently: permit and treatment records may represent planned units rather than the area that actually burned, and fire effects may be heterogeneous within mapped units \cite{Fill_Crandall_2023}. Existing fire-history products provide valuable regional information but may omit small, patchy, or unreported prescribed burns \cite{LoPresti,Vanderhoof2025SEBurnSeverity,Eidenshink2007MTBS,MTBSFAQ2026,MTBSFireMapping2026}. Earth observation could help fill these gaps, but prescribed burns are often smaller, less severe, or more spatially heterogeneous than wildfires, making them difficult to distinguish from other forms of landscape change \cite{LoPresti,Vanderhoof2025SEBurnSeverity}. Detection is further affected by cloud cover, observation timing, sensor characteristics, and post-fire vegetation recovery \cite{ZHU2017370,LI202289,cheng2023changedetectionmethodsremote}. These limitations motivate methods that integrate multiple remote-sensing signals to identify fine-scale fire effects without relying exclusively on individual spectral indices or fixed thresholds.

Geospatial foundation models offer a new representation for this problem. AlphaEarth Foundations (AEF) integrates information from multiple Earth observation sources into annual, 64-dimensional embeddings at 10~m spatial resolution \cite{Brown2025AlphaEarth}. These embeddings provide compact representations of landscape conditions that can support downstream mapping with comparatively sparse labeled data. Recent work has used AEF embedding changes to characterize agricultural transitions, land-cover change, and other landscape processes, as well as to segment wildfire burn boundaries \cite{strnad2026agriculture,strnad2026change2,hassan2025exploring,burns2026rethinking,seydi2025deeplearningbasedburnedarea}. Together, these applications show that AEF embeddings can indicate whether meaningful landscape change has occurred, but the observed change alone does not identify the process responsible. Prescribed fire may produce changes in embedding space similar to those caused by other vegetation management, flooding, harvesting, development, or seasonal variability. Detecting prescribed fire therefore requires not only change detection, but attribution of the observed change to a specific process.

Here, we evaluate whether supervised models trained on local fire-history records can recover prescribed-fire-related signals from annual AEF embeddings. We consider two formulations: tabular classification using engineered features from neighboring years, and sequence classification using a Temporal Convolutional Network (TCN) and a Transformer operating on the complete 2017--2024 embedding sequence. We evaluate Random Forest, TabPFN, TCN, and Transformer models across seven sites in Florida, New Jersey, Kansas, and Oklahoma, comparing them with an unsupervised cosine-similarity baseline that measures embedding-change magnitude. We also examine how performance varies with environmental setting, burn season, and canopy cover. Finally, we use SHAP-based feature importance to assess whether models rely on consistent AEF embedding dimensions across sites or instead learn site-specific fire signatures, providing insight into the potential transferability of AEF-based prescribed-fire detection. Although prescribed fire serves as the case study, this approach may also be useful for attributing other landscape-change processes where suitable labeled data are available.

\section{Related Work}

Remote sensing change detection has historically relied on comparing images across time to identify where the land surface has changed \cite{Lu2004}. Common approaches range from simple pixel-based comparisons, such as spectral differencing and index thresholding, to more structured methods like change vector analysis and post-classification comparison of independently classified maps \cite{Lu2004}. More recent machine learning approaches classify satellite image time series by learning from sequences of observations rather than from a single before-and-after comparison \cite{Garnot,Ru_wurm_2020, Miller_2024}. These methods have been applied to land-cover mapping, disturbance monitoring, agriculture, and other change detection tasks, but many operate directly on raw spectral observations or engineered spectral indices \cite{Miller_2024}. As a result, their performance can be sensitive to image timing, seasonal conditions, sensor characteristics, and the choice of input features \cite{ZHU2017370, cheng2023changedetectionmethodsremote}.

Geospatial foundation models provide learned embedding representations that offer an alternative to raw spectral observations for remote sensing analysis \cite{Brown2025AlphaEarth}. AlphaEarth Foundations (AEF) represents each location using a 64-dimensional embedding derived from multiple Earth observation sources, including optical imagery, radar, elevation, and climate variables \cite{Brown2025AlphaEarth}. Beyond simple pairwise comparisons, recent work has explored combining multiple years of AEF embeddings into a single input or tracking how a location's embedding evolves over longer sequences of years as ways to support change detection and attribution \cite{burns2026rethinking,strnad2026agriculture,strnad2026change2,hassan2025exploring}. AEF embeddings have also recently been used for wildfire burn-boundary segmentation with bi-temporal Siamese networks \cite{seydi2025deeplearningbasedburnedarea}, a related but distinct task from prescribed fire detection. Together, these studies suggest that embeddings can capture meaningful land-surface changes without requiring users to manually select spectral indices or features \cite{burns2026rethinking,strnad2026change2,hassan2025exploring}. Building on this point, Burns et al. \cite{burns2026rethinking} found that keeping information about pre-change conditions, rather than relying only on the magnitude of change, can be more useful for identifying what kind of change occurred. This motivates evaluating supervised AEF methods that make use of this richer temporal information.

Accurate, fine-scale prescribed fire mapping remains a persistent challenge, as existing fire history products involve tradeoffs between reporting consistency, spatial resolution, and detection sensitivity. Current fire history information comes from both operational incident archives, such as WFIGS \cite{WFIGSFullHistory2023} and IFPH \cite{InteragencyFirePerimeterHistory2025}, and remotely sensed burned-area products, such as MTBS \cite{Eidenshink2007MTBS} and SE FireMap \cite{Vanderhoof2025SEBurnSeverity}, each suited to different reporting needs, spatial scales, and fire types. Operational archives are built from agency reporting systems and provide valuable records of management activity, though their completeness and spatial precision can vary depending on how and when events are reported. Remotely sensed burned-area products, by contrast, offer more spatially consistent mapping, though they are commonly distributed at 30 m resolution and are generally designed to capture larger or more readily detectable fire events \cite{MTBSFAQ2026, MTBSFireMapping2026, Eidenshink2007MTBS}. Prior work has also explored prescribed fire detection using PALSAR data, with results indicating that detection performance can vary with environmental conditions such as fuel moisture \cite{FERNANDEZCARRILLO2019133}. These tradeoffs motivate evaluating whether AEF embeddings can support supervised prescribed fire detection at finer spatial resolution than commonly used fire history and burn severity products, offering a potential complement to existing data sources.

\section{Methods}

This study evaluates whether AlphaEarth Foundations (AEF) embeddings can support supervised, pixel-level detection of prescribed fire across seven sites spanning four states and a range of fire-adapted ecosystems. We frame prescribed fire detection as a pixel-level classification task using AEF embeddings as the sole predictive input. We compare two modeling approaches: a tabular approach, using hand-engineered temporal features derived from each pixel's immediate temporal neighbors, and a sequence-based approach, learning temporal dependencies directly from the full multi-year embedding sequence. This comparison allows us to assess whether locally engineered temporal features or learned representations spanning longer-term context more effectively capture fire-related signal. Beyond overall classification performance, we examine three prescribed-fire-relevant questions: how canopy cover, burn season, and moisture conditions relate to model performance. We also assess site-specific interpretability, evaluating whether the model relies on consistent, generalizable embedding patterns or learns site-specific signals.

\subsection{Study Sites and Data}

Analysis was performed at seven sites of interest: Avon Park Air Force Base, FL; St Marks National Wildlife Refuge, FL; Pine Barrens ecosystem, NJ; Konza Prairie, KS; and three Oklahoma sites: Lexington Wildlife Management Area, Cross Timbers Wildlife Refuge, and Okmulgee State Game Area. These sites were selected because they have frequent prescribed fires with strong documentation and record keeping, and because they span diverse ecosystems across the eastern and central United States. In Florida, Avon Park represents dry, sandy terrain in the central region, while St Marks is characterized by wet, marshy conditions along the coast. The New Jersey Pine Barrens consists of fire-adapted scrub pine and oak forests. The Great Plains sites include Konza Prairie's tallgrass prairie ecosystem in Kansas, and in Oklahoma, Lexington's mixed grassland-forest, Cross Timbers' distinctive oak savanna transitional zone, and Okmulgee's oak-hickory forests. These areas are discretized into burn blocks, where prescribed fires are applied in independent units.

The input data provided to the model are the AEF vector embeddings, provided as a 10 m resolution raster with 64 bands, with eight rasters provided for the years 2017--2024. Fire-history data are provided as an eight-band raster with possible values of 0 and 1 to represent unburned and burned pixels, respectively. Eight bands are used to account for the eight years in the range 2017--2024, the years for which AEF data were available. The fire-history data represent the target that the model aims to predict, and no other input data are used beyond the AEF vector embeddings alone. The fire-history data providers indicated that unlabeled areas can generally be treated as unburned, though this assumption may not always hold as small wildfires could go unrecorded. Burned labels also contain an element of uncertainty: because fires often spread unevenly, a burn block may be labeled as ``burned'' even if only part of the area was actually affected. As a result, pixel labels in both categories carry some degree of uncertainty.

\begin{figure}[!htbp]
    \centering
    \includegraphics[width=0.8\textwidth]{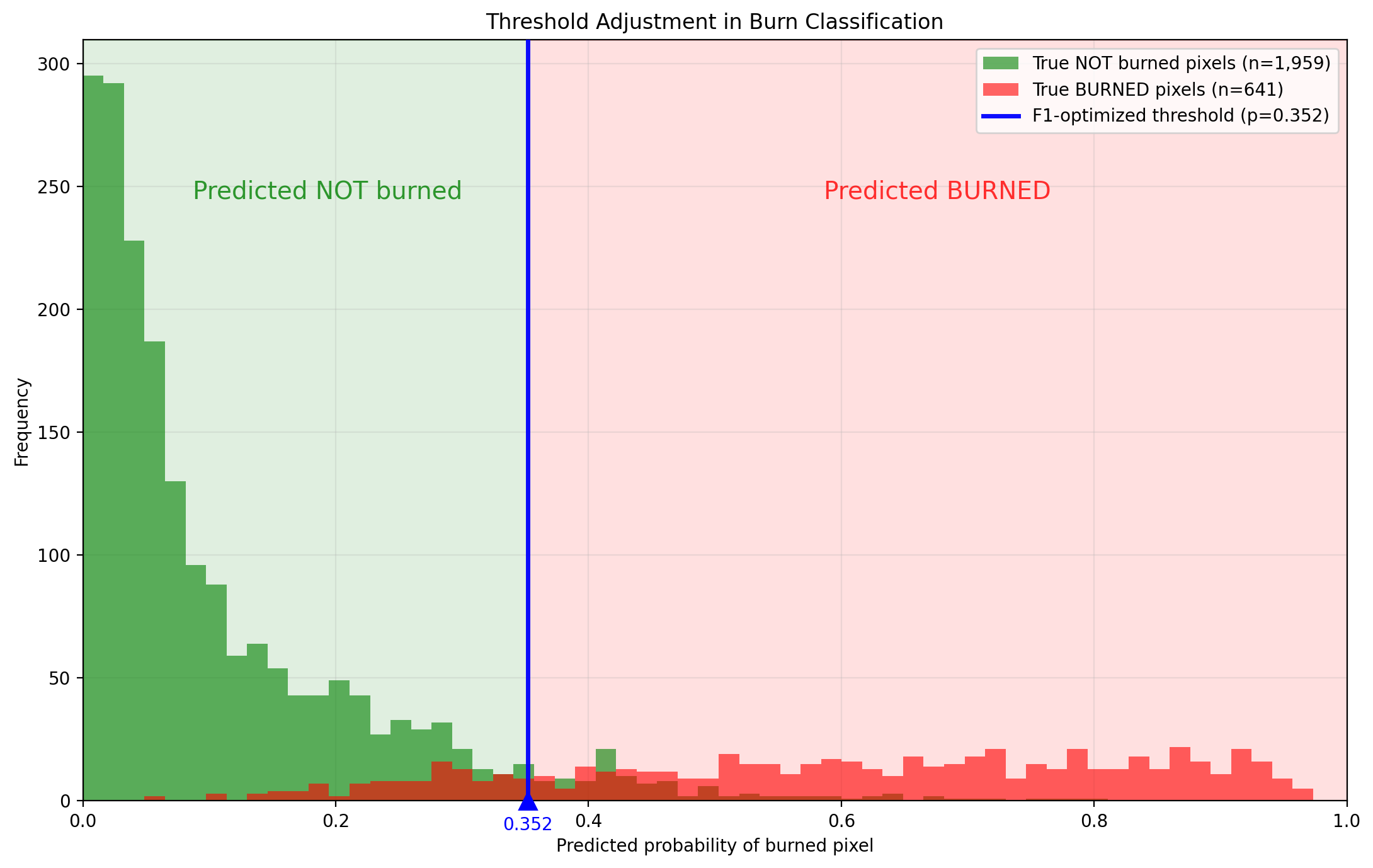}
    \caption{Threshold selection for burn classification based on predicted probabilities. The histogram shows the distribution of predicted burn probabilities for true unburned and burned pixels. The vertical blue line indicates the logit threshold selected to maximize the F1-score on the validation dataset, balancing precision and recall. Pixels to the left of the threshold are classified as unburned, while those to the right are classified as burned. Adjusting the threshold shifts this decision boundary, allowing practitioners to trade off between false positives and false negatives depending on operational priorities.}
    \label{fig:threshold}
\end{figure}

Data samples are constructed by randomly sampling pixels and split into five folds for cross-validation via random assignment according to block ID. Folds are split 3/1/1 into train, validation, and test sets. Our model outputs a continuous score, or logit, for each pixel, reflecting its confidence that fire occurred there; a threshold is then applied to this score to classify each pixel as burned or unburned. The validation set is used to select this logit threshold, an example of which is shown in Fig.~\ref{fig:threshold}. By default, we tune the threshold to balance precision and recall, i.e., the tradeoff between minimizing false alarms (areas flagged as burned that were not) and minimizing missed detections (fires that occurred but were not flagged). However, wildland fire practitioners may manually adjust the threshold to intentionally overpredict or underpredict fire occurrence in a given area, depending on operational priorities such as prioritizing complete fire detection over minimizing false positives, or vice versa.

\FloatBarrier

\subsection{Tabular Classification Approach}

Modeling approaches were divided into tabular and temporal sequence classification problems. The tabular approach constructs features for each pixel--year instance using its immediate temporal neighbors. Features are computed independently for each embedding dimension, allowing the model to isolate high-signal dimensions without interference from lower-signal components.

Let $V[t]$ denote the value of a given embedding dimension at time $t$. The following per-band features are computed:
\begin{itemize}
    \item $V[t]$: embedding value at time $t$
    \item $\Delta_{\text{pre}}[t] = V[t] - V[t-1]$
    \item $\Delta_{\text{post}}[t] = V[t+1] - V[t]$
    \item $C[t] = \Delta_{\text{pre}}[t] - \Delta_{\text{post}}[t]$
    \item $\text{Peak}[t] =
    \begin{cases}
    1 & \text{if } V[t] > V[t-1] \text{ and } V[t] > V[t+1] \\
    0 & \text{otherwise}
    \end{cases}$
    
    \item $\text{Trough}[t] =
    \begin{cases}
    1 & \text{if } V[t] < V[t-1] \text{ and } V[t] < V[t+1] \\
    0 & \text{otherwise}
    \end{cases}$
\end{itemize}

These six features are computed for each of the 64 embedding dimensions, yielding 384 per-band features.

In addition, four aggregate features are computed over the full embedding vector $E[t] \in \mathbb{R}^{64}$, capturing the geometry of temporal change, i.e., how far and in what direction the embedding moves over time:
\begin{itemize}
    \item $\Delta_{\text{pre, agg}}[t] = \|E[t] - E[t-1]\|_2$
    \item $\Delta_{\text{post, agg}}[t] = \|E[t+1] - E[t]\|_2$
    \item $D_{\text{span}}[t] = \|E[t+1] - E[t-1]\|_2$
    \item $\cos_{\text{agg}}[t] = \cos\big(E[t] - E[t-1], \; E[t+1] - E[t]\big)$
\end{itemize}

Here, $\|\cdot\|_2$ denotes the Euclidean norm. The first two terms capture the magnitude of change into and out of time $t$, respectively. The span term $D_{\text{span}}[t]$ measures the net displacement between the preceding and following time steps, enabling discrimination between transient deviations and persistent changes. The cosine similarity term $\cos_{\text{agg}}[t]$ captures the alignment between incoming and outgoing temporal changes, distinguishing consistent trends from directional reversals.

\begin{table}[!htbp]
\centering
\caption{Summary of the 388 engineered features constructed from AlphaEarth Foundations embeddings for each pixel-year instance. The first six feature types are computed independently for each of the 64 embedding dimensions to capture temporal dynamics, yielding 384 per-band features. Four aggregate features characterize geometric properties of temporal change across the full 64-dimensional embedding space.}
\label{tab:engineered_features}
\begin{tabular}{l c}
\toprule
\textbf{Feature} & \textbf{Quantity} \\
\midrule
$V[t]$ & 64 \\
$\Delta_{\text{pre}}[t]$ & 64 \\
$\Delta_{\text{post}}[t]$ & 64 \\
$C[t]$ curvature & 64 \\
Peak indicator & 64 \\
Trough indicator & 64 \\
\midrule
$\Delta_{\text{pre, agg}}$ & 1 \\
$\Delta_{\text{post, agg}}$ & 1 \\
$D_{\text{span}}$ & 1 \\ 
$\cos_{\text{agg}}$ & 1 \\
\midrule
\textbf{Total} & \textbf{388} \\
\bottomrule
\end{tabular}
\end{table}

As these features require temporal context from both preceding and subsequent observations, analysis was restricted to years 2018--2023. The boundary years, 2017 and 2024, were excluded due to the absence of complete temporal neighborhoods.

These features were used as input to Random Forest and TabPFN v3 tabular classification models. Random Forest was selected as a strong and efficient baseline due to its robustness, interpretability, and ability to handle heterogeneous feature types with minimal tuning \cite{breiman2001random}. TabPFN v3 is a transformer-based model pretrained on a large collection of synthetically generated tabular datasets \cite{tabpfnCITE3, tabpfnCITE2}. Rather than training a new model for each dataset, it uses in-context learning (ICL) to make predictions directly from the provided training examples, without any additional training. This approach allows the model to generalize across a wide range of data distributions, often matching or outperforming conventional tabular ML models, particularly on small-to-medium-sized datasets \cite{tabpfnCITE2, tabpfnCITE1}.

\FloatBarrier

\subsection{Temporal Sequence Classification Approach}

In addition to the tabular approach, which encodes temporal relationships through hand-engineered features, we also model the data directly as a sequence, similar to how sequence models are used in natural language processing. Each AEF pixel is represented as a sequence of eight yearly feature embeddings, one for each year from 2017--2024. Instead of treating each year as a separate, independent sample, the model takes the entire eight-year sequence as a single input and predicts a burn label for every year at once.

We evaluate two sequence-based architectures: a Temporal Convolutional Network (TCN) and a Transformer. Both take the same eight-year sequence of embeddings as input and output a burn probability for each of the eight years, but they differ in how information from different years is allowed to influence a given year's prediction.

The Temporal Convolutional Network (TCN) \cite{bai2018empiricalevaluationgenericconvolutional, lea2016temporalconvolutionalnetworksunified} slides a small filter across neighboring years to detect local patterns, similar in spirit to the rolling-window features used in the tabular approach, except the pattern is learned rather than hand-specified. A single layer only sees a narrow window of nearby years, but stacking multiple layers widens this view, since each layer merges information from the windows below it. With enough stacked layers, a given year's prediction can eventually draw on the entire sequence, though only indirectly, through this layer-by-layer accumulation.

The Transformer model takes a fundamentally different approach: through a mechanism called self-attention, every year can directly exchange information with every other year in the sequence within a single layer, regardless of how far apart they are in time. Rather than building up context gradually through local windows, the Transformer can immediately relate, for example, year one and year eight without needing additional layers to bridge the gap.

The sequence models differ from the tabular approach in how they handle temporal context: rather than treating each pixel-year as an independent sample with features drawn from a narrow, fixed window, they process the entire eight-year sequence jointly, letting each yearly prediction draw on information from across the sequence, gradually for the TCN and directly for the Transformer. This broader temporal context may allow the sequence models to capture longer-term dynamics that purely local features miss entirely, such as gradual multi-year vegetation trends or how a landscape recovers in the years following a fire.

The Random Forest model was run on a CPU, while the TabPFN and sequence models were run on an NVIDIA RTX 3500 Ada Generation Laptop GPU.

\FloatBarrier

\subsection{Post Hoc Environmental and Seasonal Analyses}

Despite strong overall performance, models may still be susceptible to systematic failures under specific environmental or seasonal conditions, failures that aggregate metrics alone can easily mask. To probe for this possibility, we performed several post hoc stratified analyses to assess whether classification performance varied across environmental conditions or burn timing. Rather than serving as classification inputs, these variables were used to interpret model performance across test-data subsets, as all models were trained exclusively on AEF embeddings. All post hoc analyses were conducted with TabPFN given its strong general performance across all sites.

First, at St Marks National Wildlife Refuge, we evaluated performance separately within two manually delineated subregions representing contrasting hydrologic and ecological conditions. One subregion was selected to represent a comparatively dry upland portion of the site, while the other represented a wetter marsh-dominated portion, informed by the site expert. This analysis was intended to test whether model performance differed between major environmental settings within St Marks, rather than to provide a general statistical test of water-cover effects across sites.

Second, we evaluated whether model performance varied by burn season. Each burned sample was assigned to a dormant- or growing-season category based on the recorded burn date associated with its burn event and the local site seasonal context. Performance metrics were then computed separately within each seasonal group.

Third, we assessed whether canopy cover influenced classification performance. Canopy cover values were obtained from the USFS Tree Canopy Cover dataset \cite{usfs_tcc_2026} and spatially aligned with AEF pixels from each study site. Samples were grouped into ten 10\%-wide canopy-cover bins, 0--10\%, 10--20\%, ..., 90--100\%, and balanced accuracy was computed for each bin. A linear regression model was fit to quantify the overall relationship between canopy cover and performance, with $R^{2}$ indicating the proportion of variance in balanced accuracy explained by canopy density. Higher $R^{2}$ values indicate that canopy cover strongly influences performance, while lower $R^{2}$ values suggest that canopy cover has minimal effect and that other factors drive classification accuracy.

For each stratified analysis, we report balanced accuracy and macro F1. Because these analyses were exploratory and were not used for model selection or training, results are interpreted as diagnostic evidence of model behavior rather than as causal estimates of environmental effects.

\subsection{Interpretability Analysis}

To understand model behavior and assess transferability across sites, we computed SHAP values for the Random Forest model \cite{lundberg}. We calculated SHAP values using the TreeSHAP algorithm \cite{lundberg2019consistentindividualizedfeatureattribution} across all five folds for each site. Since multiple tabular features were derived from each AEF embedding dimension, we aggregated feature-level SHAP values to the band level by summing contributions from all features originating from the same band. We report the mean band-level SHAP value across folds, which quantifies each band's contribution to model predictions. To assess consistency, we calculated the standard deviation of SHAP values across folds for each band, with lower values indicating more stable band importance within a site. By comparing band-importance patterns across sites, we can identify whether the model relies on generalizable features consistently across locations or learns site-specific patterns, providing insight into the model's transferability.

\FloatBarrier

\section{Results}

\subsection{Overall Model Performance}

\begin{table}[p]
\centering
\caption{Model performance across study sites. Values are reported as mean $\pm$ standard deviation across cross-validation folds. Bold values indicate the best model for each metric within each site. Supervised models substantially outperformed the cosine-similarity baseline at every site, with balanced accuracy improvements typically exceeding 20 percentage points. Performance was highest and most consistent at Avon Park and Pine Barrens, where balanced accuracy reached as high as 0.94 (Avon Park, TCN), and lower and more variable at the Great Plains sites, where even the best-performing model at a site achieved a balanced accuracy as low as 0.70 (Okmulgee, TabPFN). TabPFN most frequently achieved the highest macro F1 and PR AUC, while the TCN and Transformer model most often achieved the highest balanced accuracy, particularly at the Florida and Pine Barrens sites; Random Forest remained competitive at several Great Plains sites, including Konza and Lexington.}
\label{tab:site_model_results}
\adjustbox{max width=\textwidth}{
\begin{tabular}{llccccc}
\toprule
\textbf{Site} & \textbf{Model} & \textbf{Inference Time} & \textbf{Balanced} & \textbf{Macro} & \textbf{Macro} & \textbf{PR} \\
 &  & \textbf{(ms)} & \textbf{Accuracy} & \textbf{Precision} & \textbf{F1} & \textbf{AUC} \\
\midrule

\multirow{5}{*}{Avon Park (FL)}
& Cosine Similarity & $0.0001 \pm 0.0001$ & $0.6382 \pm 0.0114$ & $0.5862 \pm 0.0068$ & $0.5496 \pm 0.0069$ & $0.2784 \pm 0.0166$ \\
\cdashline{2-7}
& Random Forest & $0.0588 \pm 0.0055$ & $0.8906 \pm 0.0138$ & $0.9035 \pm 0.0225$ & $0.8961 \pm 0.0146$ & $0.9021 \pm 0.0137$ \\
& TabPFN & $13.6762 \pm 0.5987$ & $0.9304 \pm 0.0096$ & $\mathbf{0.9394 \pm 0.0099}$ & $\mathbf{0.9346 \pm 0.0070}$ & $\mathbf{0.9538 \pm 0.0071}$ \\
& TCN & $0.0037 \pm 0.0006$ & $\mathbf{0.9389 \pm 0.0043}$ & $0.9122 \pm 0.0026$ & $0.9244 \pm 0.0031$ & $0.9517 \pm 0.0081$ \\
& Transformer & $0.0067 \pm 0.0011$ & $0.9303 \pm 0.0093$ & $0.9023 \pm 0.0053$ & $0.9148 \pm 0.0048$ & $0.9437 \pm 0.0120$ \\

\midrule

\multirow{5}{*}{St. Marks (FL)}
& Cosine Similarity & $0.0001 \pm 0.0001$ & $0.6147 \pm 0.0237$ & $0.5665 \pm 0.0130$ & $0.5238 \pm 0.0181$ & $0.2695 \pm 0.0462$ \\
\cdashline{2-7}
& Random Forest & $0.0785 \pm 0.0048$ & $0.7750 \pm 0.0313$ & $0.8012 \pm 0.0334$ & $0.7831 \pm 0.0203$ & $0.7346 \pm 0.0352$ \\
& TabPFN & $14.1960 \pm 0.4150$ & $0.8102 \pm 0.0299$ & $\mathbf{0.8343 \pm 0.0294}$ & $\mathbf{0.8184 \pm 0.0183}$ & $\mathbf{0.7897 \pm 0.0456}$ \\
& TCN & $0.0039 \pm 0.0010$ & $\mathbf{0.8435 \pm 0.0320}$ & $0.7591 \pm 0.0108$ & $0.7886 \pm 0.0156$ & $0.7627 \pm 0.0490$ \\
& Transformer & $0.0076 \pm 0.0016$ & $0.8256 \pm 0.0375$ & $0.7455 \pm 0.0227$ & $0.7728 \pm 0.0253$ & $0.7358 \pm 0.0479$ \\

\midrule

\multirow{5}{*}{Pine Barrens (NJ)}
& Cosine Similarity & $0.0001 \pm 0.0001$ & $0.6619 \pm 0.0686$ & $0.6308 \pm 0.0296$ & $0.6379 \pm 0.0405$ & $0.3946 \pm 0.0618$ \\
\cdashline{2-7}
& Random Forest & $0.4084 \pm 0.0388$ & $0.8751 \pm 0.0623$ & $0.8114 \pm 0.0297$ & $0.8362 \pm 0.0407$ & $0.7675 \pm 0.1198$ \\
& TabPFN & $16.8429 \pm 1.1233$ & $0.8681 \pm 0.0719$ & $0.8373 \pm 0.0444$ & $0.8477 \pm 0.0529$ & $0.7678 \pm 0.1276$ \\
& TCN & $0.0050 \pm 0.0016$ & $0.9168 \pm 0.0092$ & $\mathbf{0.8603 \pm 0.0219}$ & $\mathbf{0.8844 \pm 0.0160}$ & $\mathbf{0.8981 \pm 0.0269}$ \\
& Transformer & $0.0094 \pm 0.0040$ & $\mathbf{0.9206 \pm 0.0136}$ & $0.8390 \pm 0.0375$ & $0.8701 \pm 0.0290$ & $0.8819 \pm 0.0411$ \\

\midrule

\multirow{5}{*}{Konza (KS)}
& Cosine Similarity & $0.0001 \pm 0.0001$ & $0.5173 \pm 0.0297$ & $0.5473 \pm 0.0604$ & $0.2936 \pm 0.0618$ & $0.2345 \pm 0.0809$ \\
\cdashline{2-7}
& Random Forest & $0.3232 \pm 0.0503$ & $\mathbf{0.7929 \pm 0.0512}$ & $0.7633 \pm 0.0252$ & $0.7639 \pm 0.0351$ & $0.7120 \pm 0.0864$ \\
& TabPFN & $15.0462 \pm 2.5891$ & $0.7813 \pm 0.0387$ & $\mathbf{0.8254 \pm 0.0529}$ & $\mathbf{0.7961 \pm 0.0365}$ & $0.7571 \pm 0.0712$ \\
& TCN & $0.0060 \pm 0.0036$ & $0.7810 \pm 0.0457$ & $0.7763 \pm 0.0424$ & $0.7740 \pm 0.0425$ & $0.7995 \pm 0.0471$ \\
& Transformer & $0.0095 \pm 0.0025$ & $0.7876 \pm 0.0301$ & $0.7851 \pm 0.0304$ & $0.7830 \pm 0.0277$ & $\mathbf{0.8124 \pm 0.0372}$ \\

\midrule

\multirow{5}{*}{Cross Timbers (OK)}
& Cosine Similarity & $0.0001 \pm 0.0001$ & $0.4769 \pm 0.0446$ & $0.1656 \pm 0.1091$ & $0.1990 \pm 0.0458$ & $0.2250 \pm 0.0566$ \\
\cdashline{2-7}
& Random Forest & $0.3428 \pm 0.0304$ & $0.7372 \pm 0.0736$ & $0.7728 \pm 0.0938$ & $0.7323 \pm 0.0505$ & $0.7158 \pm 0.1378$ \\
& TabPFN & $16.0389 \pm 2.4523$ & $0.7520 \pm 0.0945$ & $\mathbf{0.7874 \pm 0.0674}$ & $\mathbf{0.7470 \pm 0.0719}$ & $\mathbf{0.7324 \pm 0.1348}$ \\
& TCN & $0.0051 \pm 0.0020$ & $\mathbf{0.7622 \pm 0.0452}$ & $0.7303 \pm 0.0393$ & $0.7413 \pm 0.0422$ & $0.6579 \pm 0.0239$ \\
& Transformer & $0.0090 \pm 0.0025$ & $0.7377 \pm 0.0472$ & $0.7101 \pm 0.0560$ & $0.7149 \pm 0.0572$ & $0.6024 \pm 0.1092$ \\

\midrule

\multirow{5}{*}{Lexington (OK)}
& Cosine Similarity & $0.0001 \pm 0.0001$ & $0.5041 \pm 0.0474$ & $0.4969 \pm 0.0255$ & $0.3383 \pm 0.0879$ & $0.2450 \pm 0.0663$ \\
\cdashline{2-7}
& Random Forest & $0.2558 \pm 0.0441$ & $\mathbf{0.7551 \pm 0.0300}$ & $\mathbf{0.6951 \pm 0.0290}$ & $\mathbf{0.7085 \pm 0.0320}$ & $0.4756 \pm 0.1212$ \\
& TabPFN & $19.8043 \pm 2.2857$ & $0.7288 \pm 0.0429$ & $0.6597 \pm 0.0362$ & $0.6577 \pm 0.0523$ & $0.4508 \pm 0.0962$ \\
& TCN & $0.0042 \pm 0.0010$ & $0.7469 \pm 0.0388$ & $0.6834 \pm 0.0514$ & $0.6635 \pm 0.0645$ & $\mathbf{0.5755 \pm 0.2410}$ \\
& Transformer & $0.0097 \pm 0.0015$ & $0.6665 \pm 0.0827$ & $0.6280 \pm 0.0731$ & $0.5916 \pm 0.0786$ & $0.4648 \pm 0.2173$ \\

\midrule

\multirow{5}{*}{Okmulgee (OK)}
& Cosine Similarity & $0.0001 \pm 0.0001$ & $0.6023 \pm 0.0593$ & $0.5540 \pm 0.0272$ & $0.5296 \pm 0.0353$ & $0.2062 \pm 0.0746$ \\
\cdashline{2-7}
& Random Forest & $0.3241 \pm 0.0379$ & $0.6828 \pm 0.1295$ & $\mathbf{0.7446 \pm 0.1290}$ & $0.6623 \pm 0.1309$ & $0.5373 \pm 0.2533$ \\
& TabPFN & $19.8138 \pm 2.4663$ & $\mathbf{0.6992 \pm 0.1297}$ & $0.7200 \pm 0.1391$ & $\mathbf{0.6951 \pm 0.1306}$ & $\mathbf{0.5524 \pm 0.2868}$ \\
& TCN & $0.0048 \pm 0.0010$ & $0.6498 \pm 0.0561$ & $0.6302 \pm 0.0833$ & $0.6104 \pm 0.0687$ & $0.4393 \pm 0.1145$ \\
& Transformer & $0.0082 \pm 0.0022$ & $0.6200 \pm 0.0816$ & $0.5744 \pm 0.0481$ & $0.5748 \pm 0.0583$ & $0.3525 \pm 0.1091$ \\

\bottomrule
\end{tabular}
}
\end{table}

Supervised models substantially outperformed the cosine-similarity baseline at every site (Table~\ref{tab:site_model_results}). Performance was strongest and most consistent at Avon Park and Pine Barrens, where balanced accuracy exceeded 0.90 for multiple models. St. Marks performed somewhat lower, with balanced accuracy topping out at 0.84. Performance was weaker and more variable at the Great Plains sites, particularly Lexington and Okmulgee, where balanced accuracy, macro F1, and PR AUC were all lower and accompanied by substantially larger standard deviations.

No single model dominated across all sites and metrics. TabPFN most frequently achieved the highest macro F1 and PR AUC, while the TCN and Transformer models most often achieved the highest balanced accuracy, particularly at the Florida and Pine Barrens sites. Random Forest remained competitive at several Great Plains sites, including Konza and Lexington, where it matched or outperformed the sequence-based models.

Inference time differed by several orders of magnitude across models. The cosine-similarity baseline and the sequence-based models (TCN, Transformer) were fastest, requiring under 0.01 ms per sample, while Random Forest required 0.06--0.41 ms per sample and TabPFN was slowest at roughly 14--20 ms per sample.

\FloatBarrier


\subsection{Post Hoc Environmental and Seasonal Results}

Fire occurrence was substantially easier to detect at St Marks in the dry upland subregion than in the marsh-dominated subregion, with a balanced accuracy difference of 0.1655 between the two subregions.

\begin{figure}[!htbp]
    \centering
    \includegraphics[width=1.0\textwidth]{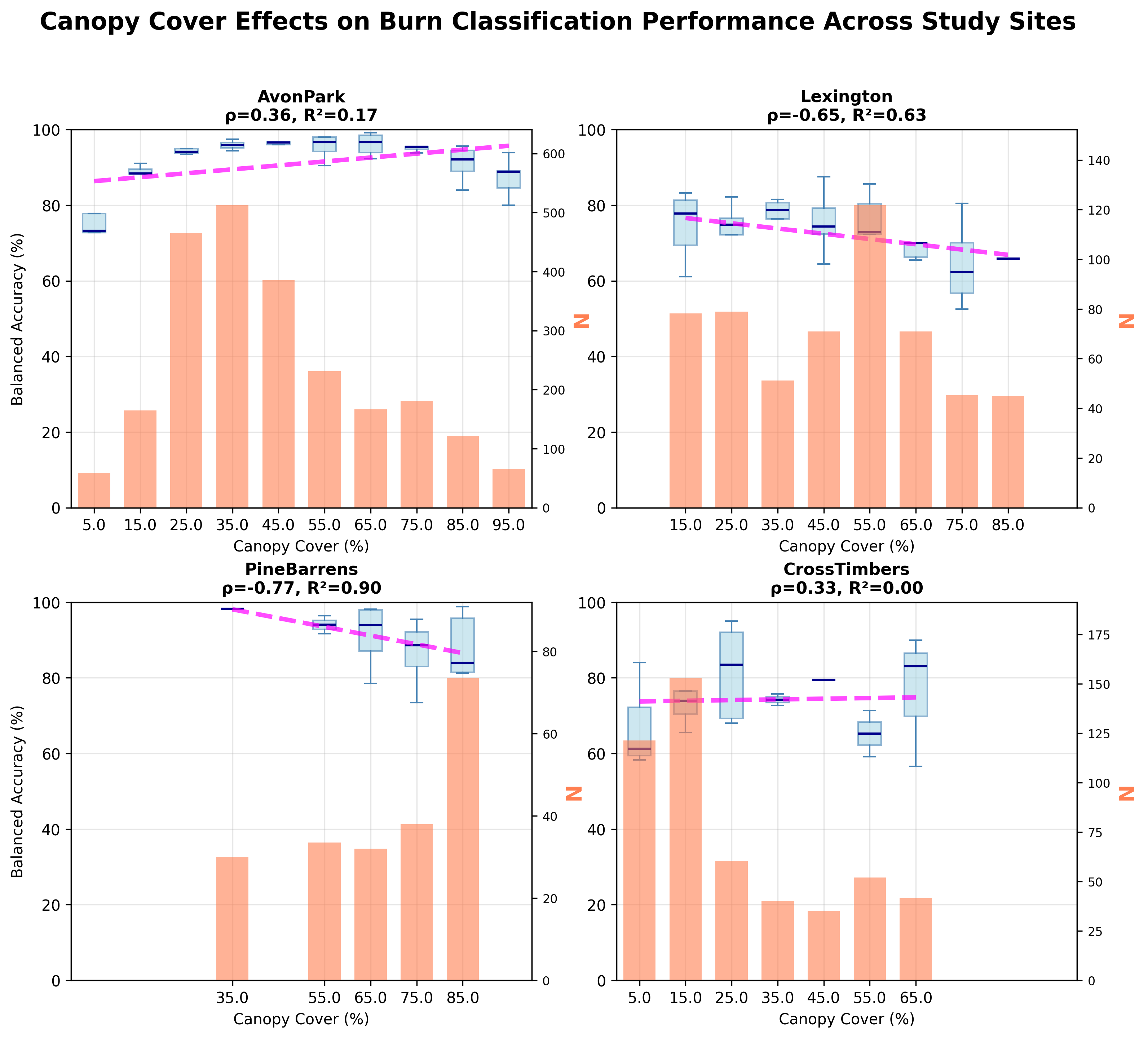}
    \caption{Performance, measured by balanced accuracy, as a function of canopy cover for Avon Park, Lexington, Pine Barrens, and Cross Timbers. Blue boxplots show balanced accuracy distributions across canopy-cover bins, with the magenta dashed line indicating the linear trend. Coral bars represent sample counts. Spearman correlation coefficients and coefficients of determination are displayed for each site. Canopy cover showed inconsistent relationships with burn-classification performance across sites, with stronger negative trends at Lexington and Pine Barrens than at the other sites.}
    \label{fig:canopy_results}
\end{figure}

Canopy cover showed inconsistent relationships with classification performance across most sites, with a mean $R^2$ of 0.267 between canopy-cover bin and balanced accuracy across the seven sites examined. Pine Barrens and Lexington stood out as the strongest outliers, showing a clear negative trend between canopy cover and balanced accuracy, while the remaining sites showed little to no relationship. Canopy-cover results for Avon Park, Lexington, Pine Barrens, and Cross Timbers are shown in Fig.~\ref{fig:canopy_results}.

Burn-season effects varied by site (Table~\ref{tab:season_performance}), with dormant-season burns generally easier to classify than growing-season burns at most sites. Avon Park and St Marks showed relatively small differences between dormant- and growing-season burns, while Konza, Cross Timbers, and Okmulgee showed much larger dormant-season advantages, with balanced accuracy differences around 0.30. Pine Barrens was excluded from this analysis as all recorded burns occurred during the dormant season.

\begin{table}[!htbp]
\centering
\caption{Performance differences between dormant- and growing-season burns. Values are dormant-season performance minus growing-season performance and are reported as mean $\pm$ standard error across cross-validation folds. Positive values indicate better performance for dormant-season burns. Dormant Prop. indicates the proportion of recorded burns occurring during the dormant season. Pine Barrens was excluded because all recorded burns occurred during the dormant season.}
\label{tab:season_performance}
\resizebox{\textwidth}{!}{%
\begin{tabular}{lrcccc}
\hline
\multicolumn{2}{c}{\textbf{Site}} & \textbf{Dormant Prop.} & \textbf{BA Diff} & \textbf{F1 Burned Diff} & \textbf{Macro F1 Diff} \\
\hline
Avon Park     & (FL) & 0.515 & $+0.017 \pm 0.001$ & $+0.018 \pm 0.004$ & $+0.012 \pm 0.002$ \\
St Marks      & (FL) & 0.616 & $-0.043 \pm 0.002$ & $-0.057 \pm 0.007$ & $-0.033 \pm 0.005$ \\
Konza         & (KS) & 0.881 & $+0.293 \pm 0.007$ & $+0.502 \pm 0.007$ & $+0.284 \pm 0.008$ \\
Cross Timbers & (OK) & 0.904 & $+0.302 \pm 0.014$ & $+0.574 \pm 0.008$ & $+0.322 \pm 0.011$ \\
Lexington     & (OK) & 0.906 & $+0.090 \pm 0.017$ & $+0.099 \pm 0.023$ & $+0.058 \pm 0.022$ \\
Okmulgee      & (OK) & 0.934 & $+0.296 \pm 0.012$ & $+0.541 \pm 0.002$ & $+0.294 \pm 0.008$ \\
\hline
\end{tabular}%
}
\end{table}

\FloatBarrier

\subsection{SHAP-Based Feature Importance}

\begin{figure}[!htbp]
    \centering
    \includegraphics[width=1.0\textwidth]{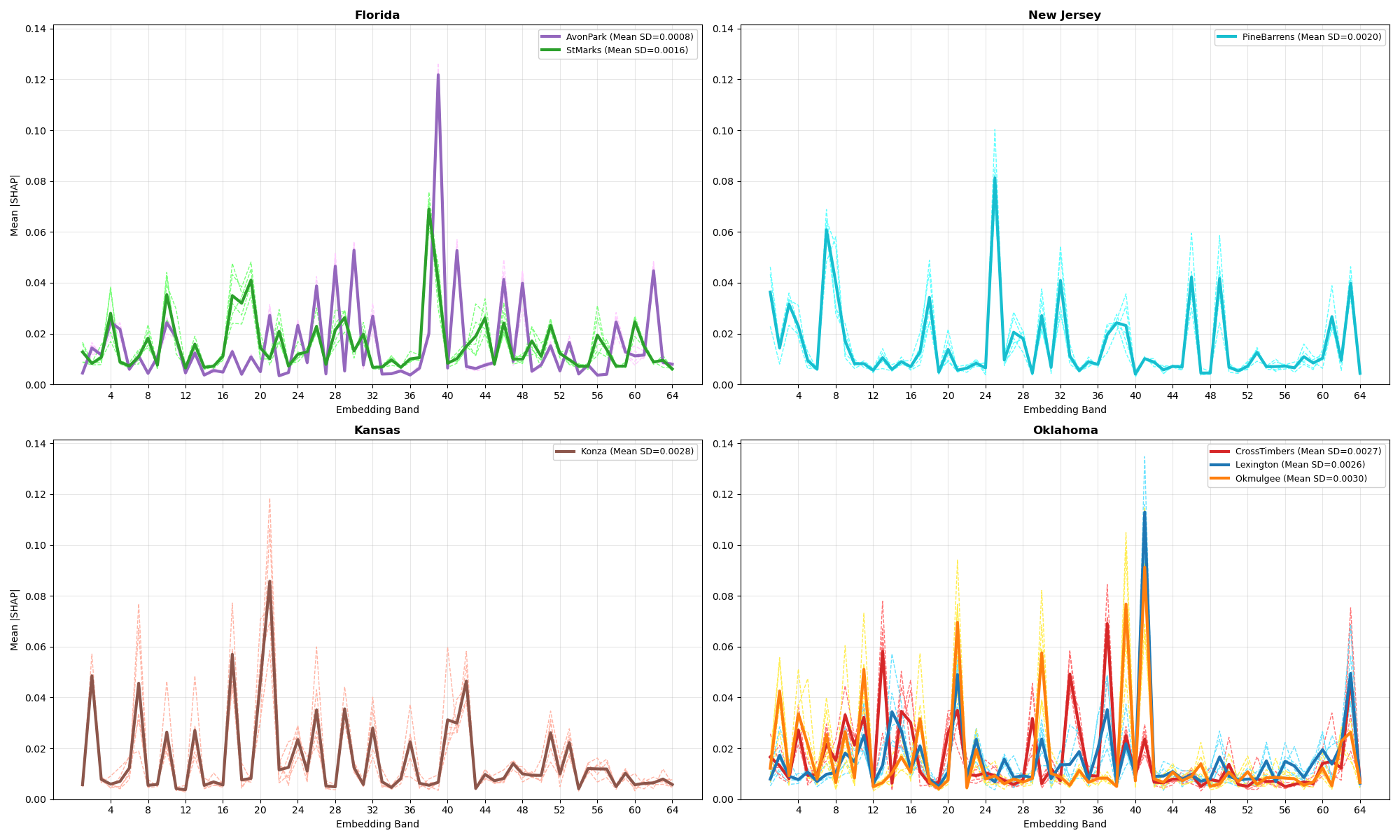}
    \caption{SHAP-based feature importance for Random Forest models across study sites. Mean absolute SHAP values are shown across the 64 AEF embedding dimensions. Solid lines represent mean SHAP values across cross-validation folds, while dashed lines indicate individual folds. Feature-importance patterns vary substantially across sites, suggesting that prescribed-fire signatures in AEF embedding space are partly site-specific. The three Oklahoma sites show more similar profiles to one another than to several ecologically distinct sites, suggesting that model transferability may depend on ecological similarity.}
    \label{fig:shap_plot}
\end{figure}

SHAP analysis of the Random Forest models showed that feature-importance patterns varied across sites (Fig.~\ref{fig:shap_plot}). Different AEF embedding dimensions contributed most strongly to predictions at different sites. Within-site fold consistency also varied, with Avon Park showing the most stable SHAP profile across cross-validation folds and other sites showing greater fold-to-fold variation. The three Oklahoma sites showed more similar SHAP profiles to one another than to several of the more ecologically distinct sites.

\FloatBarrier

\section{Discussion}

Changes in AEF embedding space can reflect many landscape processes, so prescribed-fire detection requires more information than the magnitude of annual embedding change alone. When paired with local fire-history records, annual AEF embeddings supported discrimination between prescribed-fire and non-fire observations. Performance varied by site and model, but the two sequence models generally combined high balanced accuracy with fast prediction, making them the strongest candidates for operational use. Random forest is valuable as a research tool because its feature-importance measures can help identify the AEF dimensions contributing to fire detection. The strength of these signals nevertheless depends on ecological setting and the availability and quality of labeled fire records. In a small exploratory three-class analysis, the models detected fire more reliably than they distinguished prescribed fire from wildfire, suggesting that the embeddings capture the effects of fire more clearly than fire type.

Within St. Marks, performance was lower in the marsh-dominated subregion than in the drier uplands. Faster vegetation recovery, standing water, and patchy fire effects could make burned and unburned pixels more difficult to distinguish in marshes.

The larger dormant-season detection advantage at Konza, Cross Timbers, and Okmulgee may reflect stronger seasonal differences in Great Plains grassland and woodland ecosystems. Dormant-season fires may leave longer-lasting char and altered litter signals, whereas rapid resprouting after growing-season fires could weaken detection. Because AEF embeddings are annual, these patterns may also depend on burn timing relative to the imagery used to produce the embeddings.

Canopy cover had weak relationships with detection performance at most sites, with Lexington and Pine Barrens as exceptions. Its effects may depend on vegetation type, burn severity, season, and where fire effects occur within the vegetation structure. The inconsistent relationships do not support a general conclusion about how canopy cover affects prescribed-fire detection.

SHAP results showed that models relied on different AEF dimensions across sites, with some similarity among sites within Oklahoma and, separately, among those within Florida. This regional clustering in feature importance suggests that the learned signals may reflect shared ecological or environmental conditions rather than a single, consistent signature of prescribed fire. Regional models or local calibration may therefore be more practical than a universal model, although direct cross-site testing is needed to evaluate transferability.

An important source of uncertainty is the spatial accuracy and completeness of the prescribed-fire labels. Fire-history records identify entire burn units as burned even when fire effects within those units are heterogeneous, so some pixels labeled as burned may not have experienced fire. Conversely, pixels labeled as unburned may have burned during fires that were not documented in the available records. Both forms of label error create disagreement between the recorded classes and pixel-level fire effects, weakening the distinction between classes and complicating evaluation. Nevertheless, the performance achieved at several sites indicates that the models recovered useful fire-related information despite imperfect labels.

Future work should evaluate predicted burn boundaries and their spatial coherence against field observations or independently mapped fire effects, test transfer to sites excluded from model training, and incorporate larger and more diverse prescribed-fire datasets. Labels distinguishing planned burn units from areas actually affected by fire would provide a stronger basis for pixel-level evaluation. Combining annual AEF embeddings with finer-temporal remotely sensed observations, rather than finer-temporal fire records, may help resolve burn timing and separate immediate fire effects from vegetation recovery. Larger and better-balanced datasets containing both prescribed fires and wildfires are also needed to determine whether AEF embeddings can distinguish fire type or primarily indicate that fire occurred. More broadly, the same supervised approach could be applied to other landscape processes with suitable labels, such as timber harvest, flooding, vegetation treatment, or land-cover conversion.

\section{Conclusion}

This study demonstrated that annual AlphaEarth Foundations (AEF) embeddings contain information relevant to prescribed-fire detection. Supervised models distinguished prescribed-fire observations from non-fire observations across all study sites, with the strongest models achieving balanced accuracies of 0.94 at Avon Park and 0.92 at Pine Barrens. These results show that models trained with local fire-history labels can identify fire-related patterns within the broader ecological variation represented by AEF embeddings.

The sequence models combined strong detection performance with inference times below 0.01 ms per observation, highlighting their potential for prescribed-fire monitoring across large spatial and temporal domains. Random Forest models provide a complementary research tool for examining how site context influences the embedding dimensions used to identify fire. Differences in feature importance among sites show that the models did not rely on a uniform fire signal across all locations. This variation may reflect multiple aspects of local ecological context, including fire regime, fuels, vegetation, burn season, and recovery trajectory.

Future work should test model transfer across sites and fire regimes, evaluate the amount of local training data required, and examine how environmental and fire-history information affect detection. Extending the framework beyond binary detection to estimate fire severity would be particularly valuable for characterizing variation in fire effects and supporting management applications.

Overall, temporally structured AEF embeddings offer a promising basis for identifying prescribed and other low-intensity fires that may be absent from existing records. Although high-severity wildfires are generally well documented through existing remote-sensing products, these methods could help address the current gap in low-intensity fire documentation and support the construction of more complete fire-history records. Beyond fire detection, the supervised framework developed here could also be adapted to other remote-sensing change-detection tasks, such as mapping land-cover conversion, vegetation disturbance, post-disturbance recovery, and land-management activities.

\section*{Acknowledgments}

We gratefully acknowledge the individuals and organizations who provided prescribed fire records used in this study. We thank Brett Williams and Bob Solley for the Avon Park Air Force Range data, Jon Wallace and Travis Pollard for the St Marks National Wildlife Refuge data, Patrick O'Neal for the Konza Prairie data, and John Weir, Jeff Pennington, Cameron Gammill, Brandon Baker, Jay Rouk, and collaborators for the Oklahoma prescribed fire datasets. Their data contributions and local expertise were essential to this work.

\bibliographystyle{IEEEtran}
\bibliography{references.bib}

\end{document}